\documentclass{article}

\usepackage{PRIMEarxiv}

\usepackage[utf8]{inputenc} 
\usepackage[T1]{fontenc}    
\usepackage[hidelinks]{hyperref}
\usepackage{url}            
\usepackage{booktabs}       
\usepackage{amsfonts}       
\usepackage{nicefrac}       
\usepackage{microtype}      
\usepackage[numbers,sort&compress]{natbib}
\usepackage{doi}
\usepackage{orcidlink}
\usepackage{fancyhdr}       
\usepackage{graphicx}       
\usepackage{placeins}
\usepackage{capt-of}
\graphicspath{{images/}}
\newcommand{\bestresult}[1]{{\boldmath $#1$}}

\title{Distributional Sobolev Training for Singular Fields}

\author{
  Chen Zeng \\
  School of Information Science and Engineering \\
  Southeast University \\
  Nanjing, China \\
  \texttt{chenzeng@seu.edu.cn} \\
   \And
  Qiao Wang\orcidlink{0000-0002-5271-0472}\thanks{Corresponding author.} \\
  School of Information Science and Engineering \\
  School of Economics and Management \\
  Southeast University \\
  Nanjing, China \\
  \texttt{qiaowang@seu.edu.cn} \\
}

\begin{document}
\maketitle

\begin{abstract}
In neural networks for solving partial differential equations (PDEs), differential operators are commonly evaluated using automatic differentiation or accelerated differentiation schemes. However, pointwise derivative supervision relies on classical derivatives of the reference fields, limiting its ability to represent discontinuities, derivative jumps, and other singular structures. To address this challenge, we propose Distributional Sobolev Training, a training framework that incorporates distributional derivatives into neural network optimization. Specifically, the derivatives of neural network predictions are evaluated in the weak sense by integrating the predicted fields against corresponding derivatives of compactly supported test functions, enabling direct derivative supervision through distributional formulations. This formulation naturally accommodates singular physical fields without requiring prior knowledge of singularity locations. Furthermore, distributional derivatives of any finite order can be expressed through the same integral-based formulation, allowing neural networks to incorporate high-order derivative information without repeatedly differentiating their predictions. Extensive experiments on PDE problems involving singular physical fields demonstrate that Distributional Sobolev Training achieves superior predictive performance over conventional pointwise differentiation approaches. Moreover, it achieves shorter training times than forward-propagation-based differential operator methods.
\end{abstract}


\section{Introduction}
\label{sec:introduction}
\begin{figure}[!t]
  \centering
  \includegraphics[width=\linewidth]{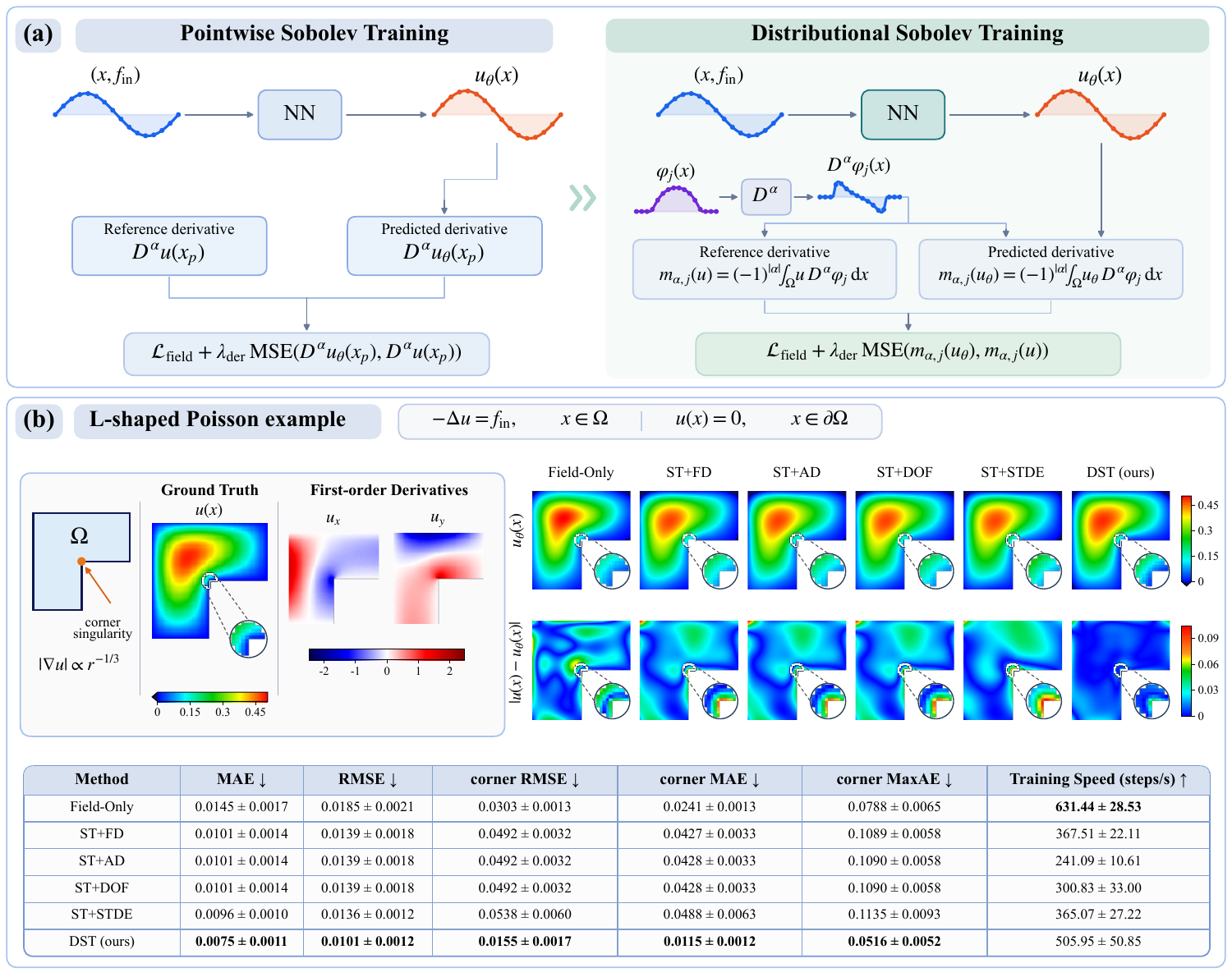}
  \caption{Pointwise and distributional Sobolev training on an L-shaped Poisson problem.
    (a) The pointwise scheme matches derivatives at sampled coordinates, while the distributional scheme matches derivative actions on common test functions. NN denotes a neural network.
    (b) Reference field and its first derivatives, predicted fields, and absolute errors. ST denotes Sobolev Training, and DST denotes Distributional Sobolev Training. The insets cover $r\leq 0.125$, where $r$ is the distance to the reentrant corner. The table reports held-out field errors and training speed as means and sample standard deviations across ten seeds.}
  \label{fig:introduction}
\end{figure}
Neural networks can approximate solutions of partial differential equations (PDEs)~\citep{raissi2019pinn} and fit continuous field representations to sampled data~\citep{sitzmann2020implicit}.
In both settings, spatial derivatives convey information that field values alone constrain only indirectly. Temperature gradients, for example, determine heat flux, and second derivatives describe how that flux changes in a homogeneous material.
Sobolev training uses this information by supplementing the field-value loss with a loss that matches derivatives of the prediction to those of the reference field~\citep{czarnecki2017sobolev}.

Pointwise Sobolev training compares classical derivatives at sampled coordinates. Automatic differentiation (AD) applies the chain rule to the network, while finite differences (FD) estimate derivatives from field values at nearby points~\citep{baydin2018automatic,fornberg1988finitedifference}.
The cost of repeated differentiation in high dimensions or at high orders has motivated more efficient evaluation schemes. Forward Laplacian and DOF propagate selected derivative quantities alongside the network activations~\citep{li2024forwardlaplacian,li2024dof}. Collapsing Taylor Mode AD groups terms that can be propagated together~\citep{dangel2025collapsing}, while the Stochastic Taylor Derivative Estimator (STDE) and its extension STDE++ use randomized Taylor-mode differentiation to estimate combinations of partial derivatives~\citep{shi2024stde,shi2026stdepp}.
However, for pointwise supervision at order $n$, the reference field must be $n$ times differentiable at the sampled points.

In many PDE problems, this smoothness breaks down at material interfaces, concentrated sources, or geometric corners. A change in conductivity can cause a jump in the normal temperature derivative even when the temperature is continuous. A concentrated source can produce a slope discontinuity, and a dipole layer can produce a jump in the field itself~\citep{leveque1994immersed,li2006immersedinterface}.
An elliptic solution can also be continuous at a reentrant corner while its gradient grows without bound as the corner is approached~\citep{kondratev1967boundary,grisvard2011elliptic,dauge1988cornerdomains}.
For fields with jumps, pointwise derivative labels in the smooth subregions omit the terms supported on the interface.

Distributional derivatives account for these interface contributions through their action on smooth, compactly supported test functions~\citep{schwartz1948distributions,hormander2003analysis}.
Integration by parts moves the differentiation onto the test function, leaving the field itself under the integral. The resulting definition applies to any locally integrable field. In a smooth region, the action is the test-weighted integral of the classical derivative. Across a jump, it also includes the interface contribution. For example, the derivative of a unit step acts by returning the test function's value at the jump, even though the pointwise derivative vanishes on both sides.
Test functions also appear in variational physics-informed networks for PDE residuals, in weak physics-informed networks for entropy conditions, and in weak-form discovery of PDEs from data~\citep{kharazmi2021hpvpinn,deryck2024wpinns,messenger2021weaksindy}.

In supervised field learning, these integrals provide derivative targets directly from the reference field values.
We propose Distributional Sobolev Training for learning singular fields with neural networks.
As shown in Figure~\ref{fig:introduction}(a), the method combines field-value supervision with matching the distributional derivative actions of the prediction and reference on the same test functions.
The same integral formulation accommodates different derivative orders and captures contributions from singularities whose locations need not be known in advance.

Figure~\ref{fig:introduction}(b) illustrates the method on an L-shaped Poisson problem, where the solution is continuous and its gradient becomes unbounded near the reentrant corner.
Using the same network architecture, we compare our method with field-only training and pointwise Sobolev training.
The proposed method gives lower field errors over the full domain, with substantially larger gains near the corner.
Its training speed is close to that of the field-only baseline.
The manufactured solution and data for this example are described in Appendix~\ref{app:manufactured-data}.

This work makes three contributions.
\begin{enumerate}
  \item We introduce Distributional Sobolev Training, a framework for learning singular fields that combines field-value fitting with supervision based on distributional derivative actions.
  \item We show how a common integral formulation captures both smooth and singular contributions across derivative orders and directions using the same neural network predictions.
  \item Our experiments show that distributional derivative supervision can improve field prediction near singularities at a lower computational cost than the pointwise methods tested.
\end{enumerate}

The remainder of this paper is organized as follows.
Section~\ref{sec:background} reviews the mathematical and computational background.
Section~\ref{sec:distributional-sobolev-training} presents the training formulation.
Section~\ref{sec:experiments} assesses the effect of distributional derivative supervision on prediction accuracy and computational cost.
Section~\ref{sec:conclusion} summarizes the findings.

\section{Background}
\label{sec:background}

Sobolev training uses spatial derivatives to supervise field predictions. The form of this supervision matters when a field has a jump in its value or slope. In this section, we review pointwise Sobolev training, define distributional derivatives, and introduce the neural network representation of physical fields.

\subsection{Sobolev Training and Pointwise Differentiation}
\label{sec:pointwise-differentiation}

A field-value loss compares predictions with reference values at sampled coordinates. Sobolev training adds a loss for spatial derivatives at those coordinates~\citep{czarnecki2017sobolev}. In one spatial dimension, the resulting objective takes the form
\begin{equation}
  \mathcal L_{\mathrm{Sob}}
  =\mathcal L_{\mathrm{field}}+\sum_{k=1}^{K}\lambda_k\mathcal L_{\partial^k},
  \label{eq:pointwise-sobolev-loss}
\end{equation}
where $\mathcal L_{\partial^k}$ measures the discrepancy between the $k$th classical derivatives of the predicted and reference fields. The weight $\lambda_k$ sets the contribution of that term, and $K$ is the highest derivative order used for supervision.

The derivative loss in Eq.~(\ref{eq:pointwise-sobolev-loss}) requires derivatives of the prediction at the supervised coordinates. For a neural network that takes the coordinate as input, let $z_0=x$ and write a layer as $z_\ell=g_\ell(z_{\ell-1})$ with the PDE condition held fixed. In reverse-mode AD with scalar output $z_L=u_\theta$, the gradient $r_\ell=\nabla_{z_\ell}u_\theta$ is propagated by
\[
  r_{\ell-1}=J_{g_\ell}(z_{\ell-1})^\top r_\ell,
  \qquad r_L=1,
\]
where $J_{g_\ell}$ is the layer Jacobian. This sweep gives $r_0=\nabla_x u_\theta$. Applying the same operation to a component of $r_0$ gives the corresponding row of the Hessian~\citep{baydin2018automatic}.
For FD, let $e_k$ be a coordinate direction and $h$ the stencil spacing. The centered first- and second-order estimates in that direction are~\citep{fornberg1988finitedifference}
\[
  \frac{u_\theta(x+h e_k)-u_\theta(x-h e_k)}{2h},
  \qquad
  \frac{u_\theta(x+h e_k)-2u_\theta(x)+u_\theta(x-h e_k)}{h^2}.
\]
On a regular grid, neighboring stencils can share field evaluations.

To accelerate the evaluation of spatial derivatives, DOF, Collapsing Taylor Mode AD, and STDE propagate derivative quantities alongside the activations during the network's forward pass. For DOF, consider a scalar activation $a=\sigma(z)$. With subscripts denoting spatial partial derivatives, its first- and second-order updates are~\citep{li2024dof}
\[
  a_k=\sigma'(z)z_k,
  \qquad
  a_{k\ell}=\sigma'(z)z_{k\ell}+\sigma''(z)z_kz_\ell.
\]
Affine layers multiply each derivative vector by the layer weight matrix. Together, the affine and activation updates propagate both pure and mixed derivatives.

Collapsing Taylor Mode AD uses the linearity of the highest-order update to compute sums of directional derivatives~\citep{dangel2025collapsing}. Let $c_{n,r}(z)$ be the coefficient of $t^n$ in the Taylor expansion of a preactivation $z$ along the coordinate line $x+t e_r$. For the activation $a=\sigma(z)$, the output coefficient of order $n$ depends linearly on the input coefficient of that order. Summing over directions gives
\[
  \sum_r c_{n,r}(a)
  =\sigma'(z)\sum_r c_{n,r}(z)+\sum_r R_{n,r},
\]
where $R_{n,r}$ depends on the lower-order coefficients along direction $r$. The lower-order coefficients are propagated separately for each direction. At order $n$, the update propagates a single coefficient summed over directions.

STDE reduces the cost of differential operator evaluation for high-dimensional inputs by sampling directions for Taylor-mode differentiation~\citep{shi2024stde}. For example, an estimator of the Laplacian draws a uniform subset $S$ of fixed size from the coordinate directions and rescales the sum over those directions
\[
  \widehat{\Delta u_\theta}(x)
  =\frac{d}{|S|}\sum_{r\in S}
    \left.\frac{\mathrm{d}^2}{\mathrm{d}t^2}u_\theta(x+t e_r)\right|_{t=0}.
\]
Each direction is included with probability $|S|/d$, so this estimator has mean $\Delta u_\theta(x)$. A mixed second derivative can also be recovered from directional derivatives. In two dimensions, $\frac{1}{4}(D_{e_1+e_2}^2-D_{e_1-e_2}^2)u_\theta$ gives the mixed derivative, where $D_v^2$ denotes the second derivative along $x+tv$ at $t=0$. For the high-order mixed partial derivatives in linear differential operators, STDE++ gives Taylor-mode constructions whose cost grows polynomially with derivative order~\citep{shi2026stdepp}.

When supervising derivatives through order $n$, these methods typically assume that the reference field is $n$ times continuously differentiable near the supervised coordinates. Many PDE solutions, however, contain jumps at material interfaces or singularities near geometric corners. The required classical derivatives may be undefined at these locations or grow without bound nearby, limiting the use of pointwise derivative supervision.

\subsection{Distributional Derivatives}
\label{sec:distributional-derivatives}

A distributional derivative is specified by how it acts on test functions. On an open domain $\Omega\subset\mathbb R^d$, a test function $\varphi\in C_c^\infty(\Omega)$ is infinitely differentiable and has compact support in the interior of $\Omega$. In one dimension, consider the integral of the $n$th derivative of a smooth field $u$ against $\varphi$. Repeated integration by parts moves the derivatives onto $\varphi$, and compact support eliminates the boundary terms. The resulting integral uses only the values of $u$, so it defines the derivative action for any $u\in L^1_{\mathrm{loc}}(\Omega)$~\citep{schwartz1948distributions,hormander2003analysis}
\begin{equation}
  \langle D^n u,\varphi\rangle
  =(-1)^n\int_\Omega u(x)\varphi^{(n)}(x)\,\mathrm{d}x.
  \label{eq:distributional-derivative-1d}
\end{equation}
In $d$ dimensions, the entries of a multi-index $\alpha=(\alpha_1,\ldots,\alpha_d)$ count the differentiations along each coordinate. The total order is $|\alpha|=\sum_{\ell=1}^d\alpha_\ell$. The corresponding action is
\begin{equation}
  \langle D^\alpha u,\varphi\rangle
  =(-1)^{|\alpha|}\int_\Omega u(x)D^\alpha\varphi(x)\,\mathrm{d}x.
  \label{eq:distributional-derivative}
\end{equation}
The derivative $D^\alpha\varphi$ on the right is classical. The formula covers pure and mixed partial derivatives of any finite order.

For the Heaviside step $H(x)$, the first-order integral in Eq.~(\ref{eq:distributional-derivative-1d}) reduces to $-\int_0^\infty\varphi'(x)\,\mathrm{d}x$ on the real line. Compact support leaves the endpoint value $\langle DH,\varphi\rangle=\varphi(0)$, the action of the Dirac mass $\delta_0$. In this case the entire action comes from the jump, since the field is constant on both sides. For the continuous ramp $x_+=\max(x,0)$, the slope away from the origin is $H$. The jump in that slope gives $\delta_0$ in the second distributional derivative.

The same mechanism applies to an internal interface $\Gamma$. Suppose $u$ is smooth up to $\Gamma$ on each side. Write $[u]=u^+-u^-$ for the jump in its traces and let $\nu$ be the unit normal pointing from the minus side to the plus side. Integration by parts on both sides gives~\citep{demkowicz2018energyspaces}
\begin{equation}
  \langle D_{x_k}u,\varphi\rangle
  =\int_{\Omega\setminus\Gamma} \partial_{x_k}u(x)\varphi(x)\,\mathrm{d}x
   +\int_\Gamma [u]\nu_k\varphi\,\mathrm{d}S.
  \label{eq:interface-derivative}
\end{equation}
If the support lies within a smooth subregion, only the volume integral contributes. If the support crosses $\Gamma$, the surface integral weights the jump by the values of the test on the interface. The factor $\nu_k$ determines how much of this jump enters the derivative in direction $x_k$. For example, a horizontal interface can contribute a surface term to $D_{x_2}u$, since its normal is vertical. When $u$ is continuous but its gradient jumps, applying Eq.~(\ref{eq:interface-derivative}) to a first derivative gives a second-order surface term.

\subsection{Neural Networks for Spatial Field Approximation}
\label{sec:coordinate-networks}

We use a neural network to predict the solution field from information about the PDE instance. We write the predicted value at position $x$ as
\begin{equation}
  u_\theta(x)=\mathcal N_\theta(x;f_{\mathrm{in}}),
  \label{eq:coordinate-field}
\end{equation}
where $\theta$ contains the network parameters and $f_{\mathrm{in}}$ specifies the instance. The condition can include a sampled source term, an initial or boundary field, or parameters that describe the coefficients or geometry. The notation covers networks that predict at a queried coordinate and networks that return a field on a grid, where $u_\theta(x)$ denotes the output at grid point $x$. Spatial derivatives act on the predicted field with $f_{\mathrm{in}}$ held fixed.

\section{Distributional Sobolev Training}
\label{sec:distributional-sobolev-training}

The pairing in Eq.~(\ref{eq:distributional-derivative}) allows us to compute derivative targets from the reference field values. A test that crosses a jump can carry its contribution into the target. In this section, we evaluate these actions for both the prediction and the reference, combine their discrepancies with the field loss, and describe how to carry out the integration on sampled data.

\subsection{Field Approximation and Distributional Derivative Evaluation}
\label{sec:derivative-evaluation}

Each of the $N$ training instances supplies a condition $f_{\mathrm{in},i}$ and reference values $u_i(x_p)$ at the sample coordinates $x_p$, $p=1,\ldots,N_x$. With the condition fixed, Eq.~(\ref{eq:coordinate-field}) gives the predicted field $u_{\theta,i}(x)=\mathcal N_\theta(x;f_{\mathrm{in},i})$. We choose compactly supported tests $\{\varphi_j\}_{j=1}^{N_\varphi}$ and use Eq.~(\ref{eq:distributional-derivative}) to define the action of derivative component $\alpha$ on test $j$
\begin{equation}
  m_{\alpha,j}(v)
  =\langle D^\alpha v,\varphi_j\rangle
  =(-1)^{|\alpha|}\int_\Omega v(x)D^\alpha\varphi_j(x)\,\mathrm{d}x
  \label{eq:derivative-action}
\end{equation}
for a field $v$. The same pairing applies to the prediction $v=u_{\theta,i}$ and the reference $v=u_i$. Each pairing gives one scalar for the selected derivative on that support. Tests at different locations and scales sample different regions of the field. Their supports can be fixed across instances independently of where the singularities occur or how many are present.

For a fixed test with support $K_j$, a field error changes its action by at most
\[
  |m_{\alpha,j}(v)-m_{\alpha,j}(\widetilde v)|
  \leq \|D^\alpha\varphi_j\|_{L^\infty(K_j)}
       \|v-\widetilde v\|_{L^1(K_j)}.
\]
This follows by taking the absolute value inside the integral in Eq.~(\ref{eq:derivative-action}). It explains how a smooth prediction can approach the actions of a discontinuous reference. Convergence of the field in $L^1(K_j)$ suffices for convergence of each fixed action on that support.

To evaluate the predicted action by quadrature, we use field values at nodes $x_{jq}$ with weights $w_{jq}$ on the support of $\varphi_j$. The integral is then approximated by
\begin{equation}
  m_{\alpha,j}(u_{\theta,i})
  \approx (-1)^{|\alpha|}
  \sum_{q=1}^{N_{q,j}} w_{jq}\,u_{\theta,i}(x_{jq})\,D^\alpha\varphi_j(x_{jq}),
  \label{eq:action-quadrature}
\end{equation}
where $N_{q,j}$ is the number of nodes. The network values at those nodes are shared across derivative components. For each component, the weights incorporate the corresponding signed derivative of the test. Section~\ref{sec:numerical-implementation} describes how we compute the actions when the reference field is sampled on a grid.

\subsection{Distributional Derivative Matching}
\label{sec:derivative-matching}

We compare the prediction and reference by pairing both with the same test. Linearity of Eq.~(\ref{eq:derivative-action}) makes the difference equal to the action of the field error
\begin{equation}
  \Delta m_{\alpha,j}^{(i)}
  =m_{\alpha,j}(u_{\theta,i})-m_{\alpha,j}(u_i)
  =m_{\alpha,j}(u_{\theta,i}-u_i).
  \label{eq:action-difference}
\end{equation}
For example, smoothing a jump can confine the error to a narrow band. Averaging over the full domain can make the field loss small. A test that crosses the band can still register the error in its derivative action. Each action is a signed integral, so field errors can also cancel within a support. The field loss continues to penalize such errors at the sampled coordinates.

At the sampled coordinates, the field loss is the mean squared error
\begin{equation}
  \mathcal L_{\mathrm{field}}
  =\frac{1}{N N_x}\sum_{i=1}^{N}\sum_{p=1}^{N_x}
       \left|u_{\theta,i}(x_p)-u_i(x_p)\right|^2.
  \label{eq:field-loss}
\end{equation}
Let $\mathcal A$ denote the supervised multi-indices and $\mathcal O$ their derivative orders. The set $\mathcal A_n=\{\alpha\in\mathcal A:|\alpha|=n\}$ contains the components of order $n$. Reference actions can differ in magnitude across components. We therefore measure each action difference in units of $s_\alpha$, the root-mean-square reference action for component $\alpha$ across the training instances and tests. A positive lower bound keeps the normalization finite for small reference actions. For each order, we average the squared residuals over its components, instances, and tests. The derivative loss gives the averages equal weight across orders
\begin{equation}
  \mathcal L_{\mathrm{der}}
  =\frac{1}{|\mathcal O|}\sum_{n\in\mathcal O}
    \frac{1}{N N_\varphi|\mathcal A_n|}
    \sum_{i=1}^{N}\sum_{j=1}^{N_\varphi}\sum_{\alpha\in\mathcal A_n}
    \left|\frac{\Delta m_{\alpha,j}^{(i)}}{s_\alpha}\right|^2.
  \label{eq:distributional-derivative-loss}
\end{equation}
Combining the field and derivative losses gives
\begin{equation}
  \mathcal L_{\mathrm{train}}
  =\mathcal L_{\mathrm{field}}+\lambda_{\mathrm{der}}\mathcal L_{\mathrm{der}},
  \label{eq:distributional-training-loss}
\end{equation}
where $\lambda_{\mathrm{der}}$ sets the weight of derivative supervision. Both losses contribute to the gradient with respect to $\theta$. In Eq.~(\ref{eq:action-quadrature}), the quadrature weights and test derivatives are fixed during training. Backpropagation through the action loss therefore differentiates the predicted field values with respect to $\theta$.

\subsection{Numerical Implementation}
\label{sec:numerical-implementation}

We form compact tensor-product tests with centers and widths chosen to cover different parts of the domain. A test centered at $c_j$ has the form
\[
  \varphi_j(x)=a_j\prod_{k=1}^d
  \psi\!\left(\frac{x_k-c_{j,k}}{r_{j,k}}\right),
\]
where $r_{j,k}$ is its half-width along direction $k$, $\psi$ is supported on $[-1,1]$, and $a_j$ is a scale factor. Differentiating with respect to $x_k$ once introduces a multiplier of $r_{j,k}^{-1}$. The factors can be smooth bumps or compactly supported piecewise polynomials with continuous derivatives through the highest order evaluated. Their derivatives in Eq.~(\ref{eq:derivative-action}) are bounded and compactly supported.

For cell-centered data, we approximate each field as constant on cell $C_p$ using its value at the center. Integrating the signed test derivative over each cell gives
\begin{equation}
  W_{\alpha,j,p}=(-1)^{|\alpha|}\int_{C_p}D^\alpha\varphi_j(x)\,\mathrm{d}x,
  \qquad
  m_{\alpha,j}(v)\approx\sum_{p=1}^{N_x} W_{\alpha,j,p}\,v(x_p).
  \label{eq:action-cell-weights}
\end{equation}
On a Cartesian grid, the cell integral is a product of one-dimensional integrals. Gauss--Legendre quadrature can evaluate the undifferentiated factors. For first- and second-order factors, the fundamental theorem of calculus gives endpoint differences of the test factor and its first derivative, respectively.
We assemble these weights once for the chosen tests and apply the same matrix to predicted and reference values. Equation~(\ref{eq:action-difference}) lets us compute the action difference in one matrix multiplication with the grid of field errors. The predictions on this grid also supply the field loss.

When a field can be evaluated directly at quadrature nodes, Eq.~(\ref{eq:action-quadrature}) can be applied using a tensor-product Gauss--Legendre rule on the test support. For a piecewise smooth field with a known interface, the integral can be split at that interface and each smooth piece integrated separately.

\begingroup
\renewcommand{\topfraction}{0.93}
\renewcommand{\textfraction}{0.06}
\setlength{\floatsep}{9pt plus 2pt minus 2pt}
\setlength{\textfloatsep}{14pt plus 2pt minus 3pt}
\section{Experiments}
\label{sec:experiments}

In this section, we first use two manufactured solutions to evaluate field prediction near a curved jump interface and a line heat source. We then compare prediction accuracy on the Representative PDE Benchmarks and measure how the cost of derivative supervision changes with input dimension and derivative order. Finally, we ablate the supervision terms and examine the sensitivity of DST to its training parameters. The experiments use an NVIDIA RTX PRO 6000 GPU with 96\,GB of memory. Table~\ref{tab:training-settings} summarizes the networks and training settings.

\subsection{Prediction of Singular Fields}
\label{sec:singular-field-prediction}

Each PDE dataset contains 100 manufactured solutions on an $80\times80$ cell-centered grid, split into 70 training, 20 validation, and 10 test instances. The solutions and input sampling are specified in Appendix~\ref{app:manufactured-data}. All methods use the same 96 condition measurements and a coordinate MLP with three width-100 tanh layers and 30,201 parameters. They share initial weights within each of ten seeds and run for 5,000 Adam updates. Checkpoint and derivative-weight selection use validation field MSE (Appendix~\ref{app:training-settings}). Training uses single precision with TF32 disabled, and evaluation uses double precision.

In the method labels, ST denotes Sobolev Training and DST denotes Distributional Sobolev Training. Field-Only uses field MSE. ST+FD, ST+AD, ST+DOF, and ST+STDE add pointwise supervision via centered differences, reverse-mode AD, forward derivative propagation, and randomized Taylor-mode differentiation, respectively. They share analytic labels at points whose centered stencil stays inside the domain and on one side of the singularity. DST adds the loss in Eq.~(\ref{eq:distributional-training-loss}), using products of the factor $\exp(1-1/(1-t^2))$ on $|t|<1$, extended by zero. Tests are placed independently of the singularity. Both derivative losses normalize components by their training reference RMS and weight the two orders equally.

For errors $z_k$ indexed by $\mathcal I$, we use
\begin{equation}
  \mathrm{MAE}=\frac{1}{|\mathcal I|}\sum_{k\in\mathcal I}|z_k|,
  \qquad
  \mathrm{RMSE}=\left(\frac{1}{|\mathcal I|}\sum_{k\in\mathcal I}z_k^2\right)^{1/2}.
  \label{eq:experiment-error-metrics}
\end{equation}
We report field MAE and RMSE over the domain and field RMSE within two grid spacings of the singularity. We compute action RMSE for all five first- and second-order components on 96 held-out tests, grouping the errors by crossing and smooth supports. Predictions use a $96\times96$ Gauss--Legendre rule per support. Reference integrals use 96 nodes per axis on each side of the singularity. We report training speed in steps/s, with one step per Adam update. The timed interval runs from the first update through checkpoint writing and includes validation and logging. The tables give means and sample standard deviations across seeds.

\medskip
\noindent\textit{Steady advection--diffusion with a curved jump interface.}
On $\Omega=(0,1)^2$, the coordinate $\eta(x,y)=y+0.32\sin(2\pi x)y(1-y)$ labels the streamlines. In the coordinates $(x,\eta)$, the steady equation and boundary data are
\begin{equation}
  -\kappa\,\partial_{xx}\widetilde u+v\,\partial_x\widetilde u=\widetilde f,
  \qquad \widetilde u(0,\eta)=g(\eta),\qquad \widetilde u(1,\eta)=0,
  \label{eq:experiment-advection-diffusion}
\end{equation}
where $x$ is differentiated at fixed $\eta$, and $\kappa$ and $v$ are the diffusivity and advection speed.
The inflow profile is $g(\eta)=b+A H(\eta-\xi)$, with $H$ the Heaviside function.
The models predict $u(x,y)=\widetilde u(x,\eta(x,y))$ from 64 interior forcing observations and 32 inflow interval averages.
The inflow jump persists along $\eta(x,y)=\xi$, contributing a Dirac mass to $D_yu$ and its derivative to $D_{yy}u$ in a transverse section. The interface band uses Euclidean distance to the curve.

Field errors concentrate around the jump in Figure~\ref{fig:advection-diffusion}. DST gives the lowest full-domain and interface-band RMSE for every seed. It also gives the lowest mean action errors for all five components on crossing and smooth supports (Table~\ref{tab:advection-diffusion}). These include $D_yu$ and $D_{yy}u$, whose actions reflect the jump most directly.

\begin{figure}[!tbp]
  \centering
  \includegraphics[width=0.98\linewidth]{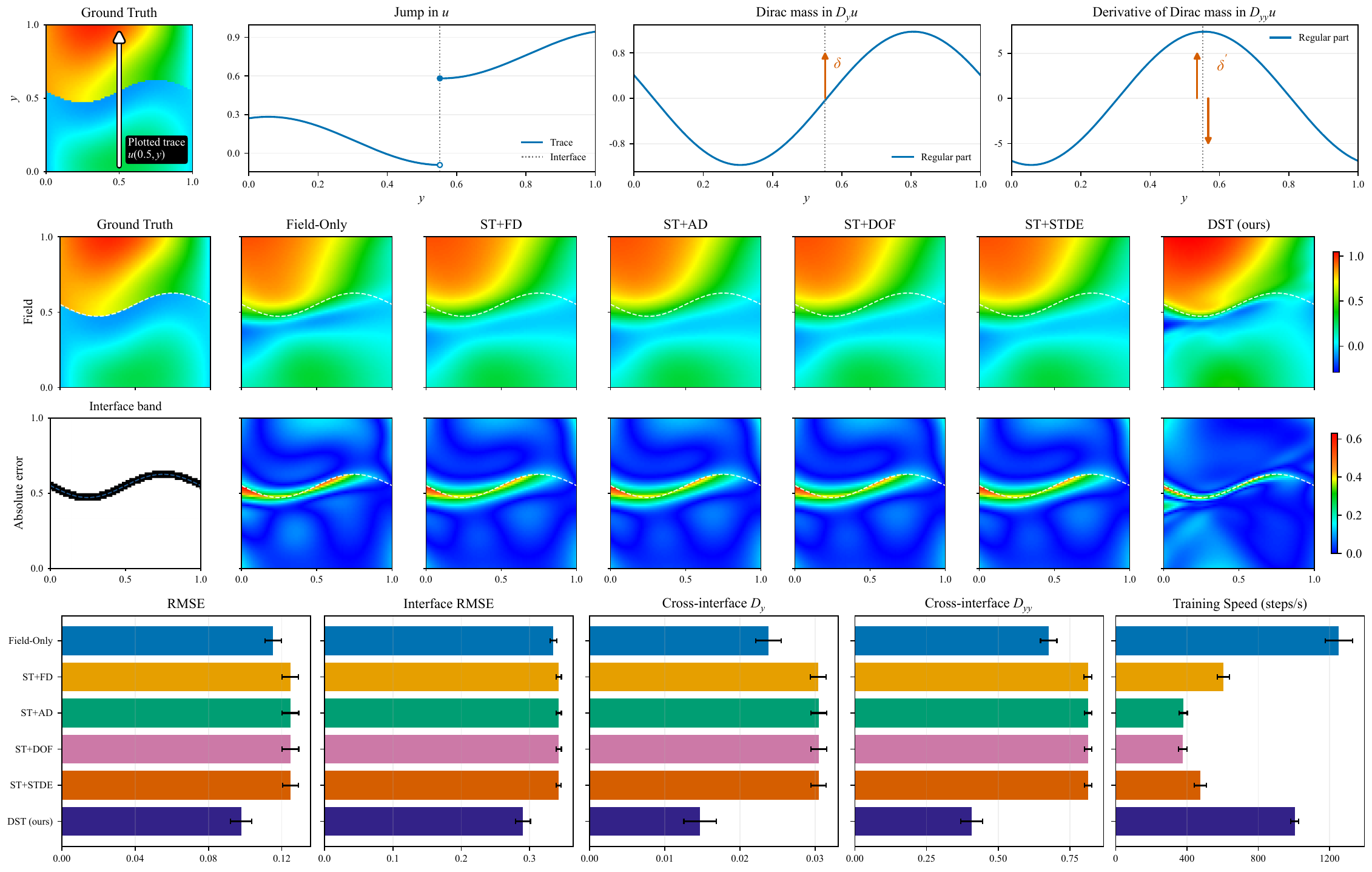}
  \caption{Curved jump interface in steady advection--diffusion. The transverse reference trace at $x=0.5$ shows the jump and its singular derivative terms. The maps show a held-out field and its prediction errors. The bars report field errors, cross-interface action errors, and training speed. ST denotes Sobolev Training, and DST denotes Distributional Sobolev Training.}
  \label{fig:advection-diffusion}

  \par\medskip
  \begin{minipage}{\linewidth}
    \centering
    \setlength{\abovecaptionskip}{0pt}
    \setlength{\belowcaptionskip}{6pt}
    \captionof{table}{Steady advection--diffusion results. Errors are in units of $10^{-3}$ and training speed is in steps/s. Values are means and sample standard deviations over ten seeds. Bold marks the best mean at the displayed precision.}
    \label{tab:advection-diffusion}
    \footnotesize
    \setlength{\tabcolsep}{1.2pt}
    \renewcommand{\arraystretch}{1.03}
    \begin{tabular*}{\linewidth}{@{\extracolsep{\fill}}l*{6}{c}@{}}
      \toprule
      Metric & Field-Only & ST+FD & ST+AD & ST+DOF & ST+STDE & DST (ours) \\
      \midrule
      \multicolumn{7}{@{}l}{Field errors} \\
      \quad MAE & $72.73\pm3.79$ & $79.43\pm3.74$ & $79.49\pm3.73$ & $79.49\pm3.73$ & $79.60\pm3.57$ & \bestresult{63.60\pm4.99} \\
      \quad RMSE & $115.30\pm4.47$ & $124.62\pm4.53$ & $124.69\pm4.52$ & $124.69\pm4.52$ & $124.78\pm4.35$ & \bestresult{97.85\pm5.70} \\
      \quad Interface RMSE & $334.69\pm4.96$ & $342.57\pm3.80$ & $342.62\pm3.79$ & $342.62\pm3.79$ & $342.55\pm3.61$ & \bestresult{290.24\pm10.87} \\
      \addlinespace[3pt]
      \multicolumn{7}{@{}l}{Action RMSE, crossing supports} \\
      \quad $D_{x}u$ & $10.77\pm0.68$ & $12.71\pm0.48$ & $12.72\pm0.47$ & $12.72\pm0.47$ & $12.70\pm0.46$ & \bestresult{5.75\pm0.62} \\
      \quad $D_{y}u$ & $23.80\pm1.69$ & $30.44\pm1.06$ & $30.48\pm1.06$ & $30.48\pm1.06$ & $30.47\pm1.01$ & \bestresult{14.70\pm2.15} \\
      \quad $D_{xx}u$ & $121.88\pm6.03$ & $139.10\pm3.44$ & $139.18\pm3.42$ & $139.18\pm3.42$ & $138.98\pm3.42$ & \bestresult{60.60\pm4.72} \\
      \quad $D_{xy}u$ & $193.72\pm9.33$ & $227.50\pm4.74$ & $227.68\pm4.71$ & $227.68\pm4.71$ & $227.61\pm4.60$ & \bestresult{98.33\pm10.71} \\
      \quad $D_{yy}u$ & $676.04\pm28.56$ & $812.47\pm13.05$ & $813.24\pm12.95$ & $813.24\pm12.95$ & $813.38\pm12.27$ & \bestresult{407.30\pm37.29} \\
      \addlinespace[3pt]
      \multicolumn{7}{@{}l}{Action RMSE, smooth supports} \\
      \quad $D_{x}u$ & $4.72\pm0.39$ & $4.79\pm0.44$ & $4.80\pm0.44$ & $4.80\pm0.44$ & $4.78\pm0.41$ & \bestresult{3.58\pm0.18} \\
      \quad $D_{y}u$ & $7.92\pm0.79$ & $9.04\pm0.69$ & $9.06\pm0.69$ & $9.06\pm0.69$ & $9.03\pm0.68$ & \bestresult{6.67\pm0.42} \\
      \quad $D_{xx}u$ & $41.47\pm2.46$ & $39.43\pm2.00$ & $39.43\pm2.00$ & $39.43\pm2.00$ & $39.49\pm1.92$ & \bestresult{27.59\pm0.90} \\
      \quad $D_{xy}u$ & $39.38\pm1.88$ & $36.97\pm2.20$ & $36.97\pm2.20$ & $36.97\pm2.20$ & $36.92\pm2.19$ & \bestresult{30.03\pm1.49} \\
      \quad $D_{yy}u$ & $153.82\pm8.60$ & $145.72\pm5.01$ & $145.74\pm4.99$ & $145.74\pm4.99$ & $145.97\pm4.22$ & \bestresult{122.89\pm9.44} \\
      \midrule
      Training speed & \bestresult{1252.5\pm76.5} & $604.4\pm32.8$ & $378.7\pm23.4$ & $376.6\pm23.7$ & $474.8\pm33.8$ & $1005.0\pm22.3$ \\
      \bottomrule
    \end{tabular*}
  \end{minipage}
\end{figure}

\medskip
\noindent\textit{Steady heat conduction with a line source and radiative loss.}
A horizontal line source at $y=y_h$ heats a thin plate on the unit square. The dimensionless temperature rise $u$ above ambient satisfies
\begin{equation}
  -\kappa\Delta u+\beta\bigl[(1+u)^4-1\bigr]
  =q_{\mathrm{area}}(x,y)+q_\ell(x)\delta(y-y_h),
  \qquad u|_{\partial\Omega}=0,
  \label{eq:experiment-line-source}
\end{equation}
where $\kappa$ is the thermal conductivity and $\beta$ is the radiative loss coefficient.
The models receive 64 areal source observations and 16 samples each of the line-source moments $q_\ell(x)$ and $y_hq_\ell(x)$. The temperature is continuous across the heater, and $\partial_yu$ jumps by $-q_\ell(x)/\kappa$ from below to above. This is the coefficient of the line Dirac mass in $D_{yy}u$. The heater band is $|y-y_h|\leq 2h$, with grid spacing $h$.

DST gives the lowest full-domain and heater-band RMSE for every seed, with larger gains in the heater band (Figure~\ref{fig:line-source}, Table~\ref{tab:line-source}). It also gives the lowest mean action errors for all five components on both crossing and smooth supports, including the cross-heater $D_{yy}u$ action that carries the slope jump.

Across both PDEs, DST trains faster than every pointwise Sobolev baseline by reusing the predictions needed for the field loss. Field-Only has the highest training speed overall.

\begin{figure}[!tbp]
  \centering
  \includegraphics[width=0.98\linewidth]{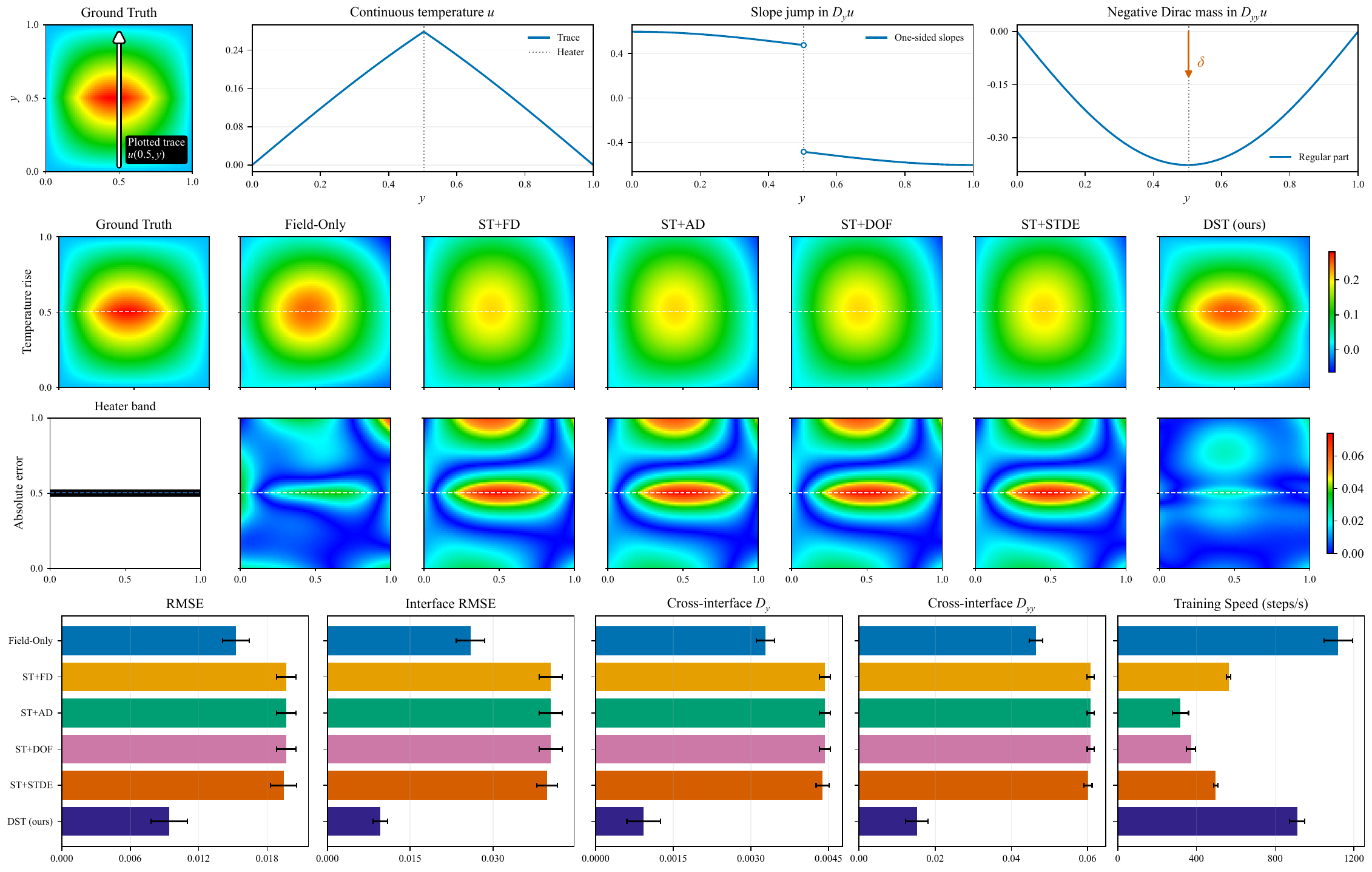}
  \caption{Steady heat conduction with a line source and radiative loss. The transverse reference trace at $x=0.5$ shows a continuous temperature, a slope jump, and the negative Dirac term in $D_{yy}u$. The maps show a held-out field and its prediction errors. The bars report field errors, cross-heater action errors, and training speed. ST denotes Sobolev Training, and DST denotes Distributional Sobolev Training.}
  \label{fig:line-source}

  \par\medskip
  \begin{minipage}{\linewidth}
    \centering
    \setlength{\abovecaptionskip}{0pt}
    \setlength{\belowcaptionskip}{6pt}
    \captionof{table}{Line-source heat conduction results. Errors are in units of $10^{-3}$ and training speed is in steps/s. Values are means and sample standard deviations over ten seeds. Bold marks the best mean at the displayed precision.}
    \label{tab:line-source}
    \footnotesize
    \setlength{\tabcolsep}{1.2pt}
    \renewcommand{\arraystretch}{1.03}
    \begin{tabular*}{\linewidth}{@{\extracolsep{\fill}}l*{6}{c}@{}}
      \toprule
      Metric & Field-Only & ST+FD & ST+AD & ST+DOF & ST+STDE & DST (ours) \\
      \midrule
      \multicolumn{7}{@{}l}{Field errors} \\
      \quad MAE & $11.85\pm0.93$ & $14.50\pm0.53$ & $14.50\pm0.53$ & $14.50\pm0.53$ & $14.38\pm0.80$ & \bestresult{7.14\pm1.21} \\
      \quad RMSE & $15.27\pm1.18$ & $19.68\pm0.86$ & $19.68\pm0.86$ & $19.68\pm0.86$ & $19.44\pm1.15$ & \bestresult{9.41\pm1.60} \\
      \quad Heater RMSE & $25.92\pm2.54$ & $40.50\pm2.08$ & $40.51\pm2.08$ & $40.51\pm2.08$ & $39.79\pm1.86$ & \bestresult{9.58\pm1.36} \\
      \addlinespace[3pt]
      \multicolumn{7}{@{}l}{Action RMSE, crossing supports} \\
      \quad $D_{x}u$ & $1.54\pm0.26$ & $1.44\pm0.19$ & $1.44\pm0.19$ & $1.44\pm0.19$ & $1.50\pm0.19$ & \bestresult{0.56\pm0.11} \\
      \quad $D_{y}u$ & $3.28\pm0.18$ & $4.43\pm0.11$ & $4.43\pm0.11$ & $4.43\pm0.11$ & $4.38\pm0.13$ & \bestresult{0.93\pm0.32} \\
      \quad $D_{xx}u$ & $15.42\pm2.35$ & $11.66\pm1.49$ & $11.66\pm1.49$ & $11.66\pm1.49$ & $12.21\pm1.57$ & \bestresult{2.68\pm0.35} \\
      \quad $D_{xy}u$ & $10.08\pm0.50$ & $10.21\pm0.34$ & $10.21\pm0.34$ & $10.21\pm0.34$ & $10.27\pm0.40$ & \bestresult{3.24\pm0.64} \\
      \quad $D_{yy}u$ & $46.43\pm1.79$ & $60.77\pm0.89$ & $60.77\pm0.89$ & $60.77\pm0.89$ & $60.11\pm1.06$ & \bestresult{15.17\pm2.96} \\
      \addlinespace[3pt]
      \multicolumn{7}{@{}l}{Action RMSE, smooth supports} \\
      \quad $D_{x}u$ & $1.14\pm0.11$ & $0.91\pm0.09$ & $0.91\pm0.09$ & $0.91\pm0.09$ & $0.95\pm0.07$ & \bestresult{0.47\pm0.07} \\
      \quad $D_{y}u$ & $1.59\pm0.07$ & $2.56\pm0.07$ & $2.56\pm0.07$ & $2.56\pm0.07$ & $2.50\pm0.11$ & \bestresult{0.60\pm0.11} \\
      \quad $D_{xx}u$ & $9.87\pm1.15$ & $6.74\pm0.84$ & $6.74\pm0.84$ & $6.74\pm0.84$ & $7.11\pm0.72$ & \bestresult{2.44\pm0.27} \\
      \quad $D_{xy}u$ & $6.63\pm0.66$ & $7.16\pm0.47$ & $7.16\pm0.47$ & $7.16\pm0.47$ & $7.21\pm0.66$ & \bestresult{2.18\pm0.27} \\
      \quad $D_{yy}u$ & $21.07\pm0.81$ & $14.97\pm0.32$ & $14.97\pm0.32$ & $14.97\pm0.32$ & $15.58\pm0.65$ & \bestresult{8.25\pm1.54} \\
      \midrule
      Training speed & \bestresult{1120.6\pm73.1} & $563.2\pm11.3$ & $319.4\pm40.3$ & $372.8\pm22.9$ & $497.8\pm10.9$ & $911.5\pm38.3$ \\
      \bottomrule
    \end{tabular*}
  \end{minipage}
\end{figure}

\subsection{Prediction on Representative PDE Benchmarks}
\label{sec:rpb-prediction}

We evaluate field prediction on the eight tasks in the Representative PDE Benchmarks (RPB)~\citep{raonic2023cno}. The tasks cover the Poisson and wave equations, smooth and discontinuous transport, the Allen--Cahn and Navier--Stokes equations, Darcy flow, and compressible flow around an airfoil. The Poisson and wave tasks have smooth multiscale solutions. Discontinuous transport preserves a jump at the boundary of a moving disk, and Allen--Cahn solutions develop steep transition layers. The benchmark also includes jumps in the Darcy permeability and a thin shear layer in the Navier--Stokes initial condition.

\begin{figure}[!tp]
  \centering
  \includegraphics[width=0.94\linewidth]{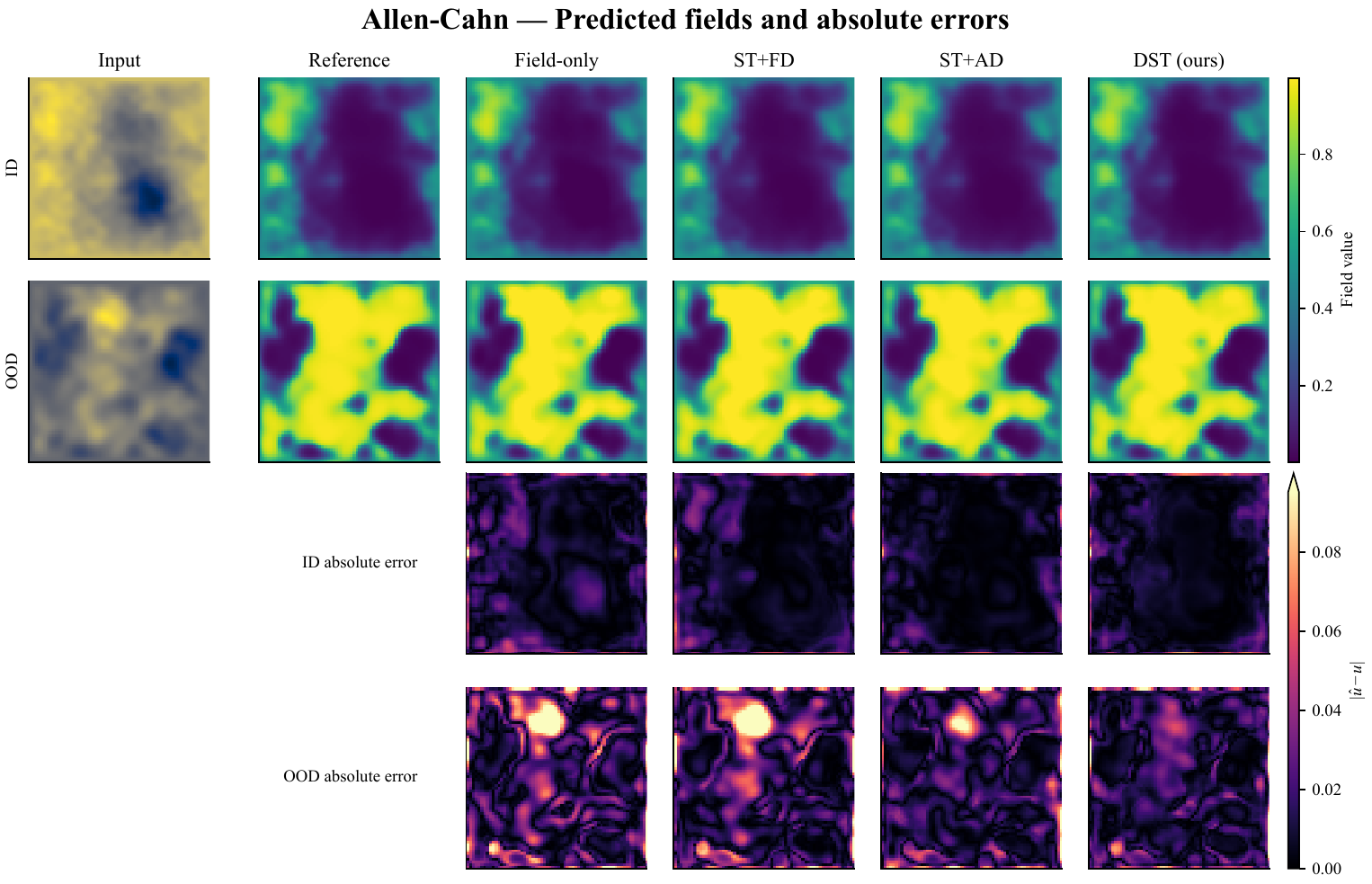}
  \caption{Allen--Cahn field predictions on one ID and one OOD test instance. The first two rows show the input, reference, and predicted fields. The lower rows show the pointwise absolute errors. Each color scale is shared across methods and splits.}
  \label{fig:rpb-allen-cahn-fields}
  \par\medskip
  \includegraphics[width=0.94\linewidth]{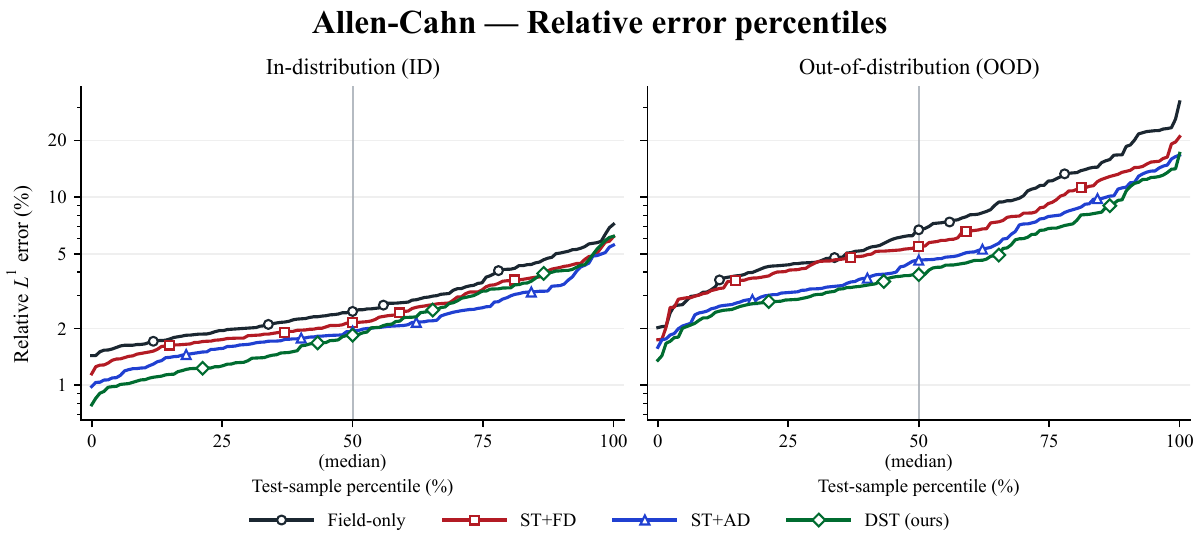}
  \caption{Relative $L^1$ error percentiles for the Allen--Cahn ID and OOD test sets. The markers at the 50th percentile indicate the test-set medians. The vertical axis uses a logarithmic scale.}
  \label{fig:rpb-allen-cahn-errors}
\end{figure}

\begin{figure}[!tp]
  \centering
  \includegraphics[width=0.94\linewidth]{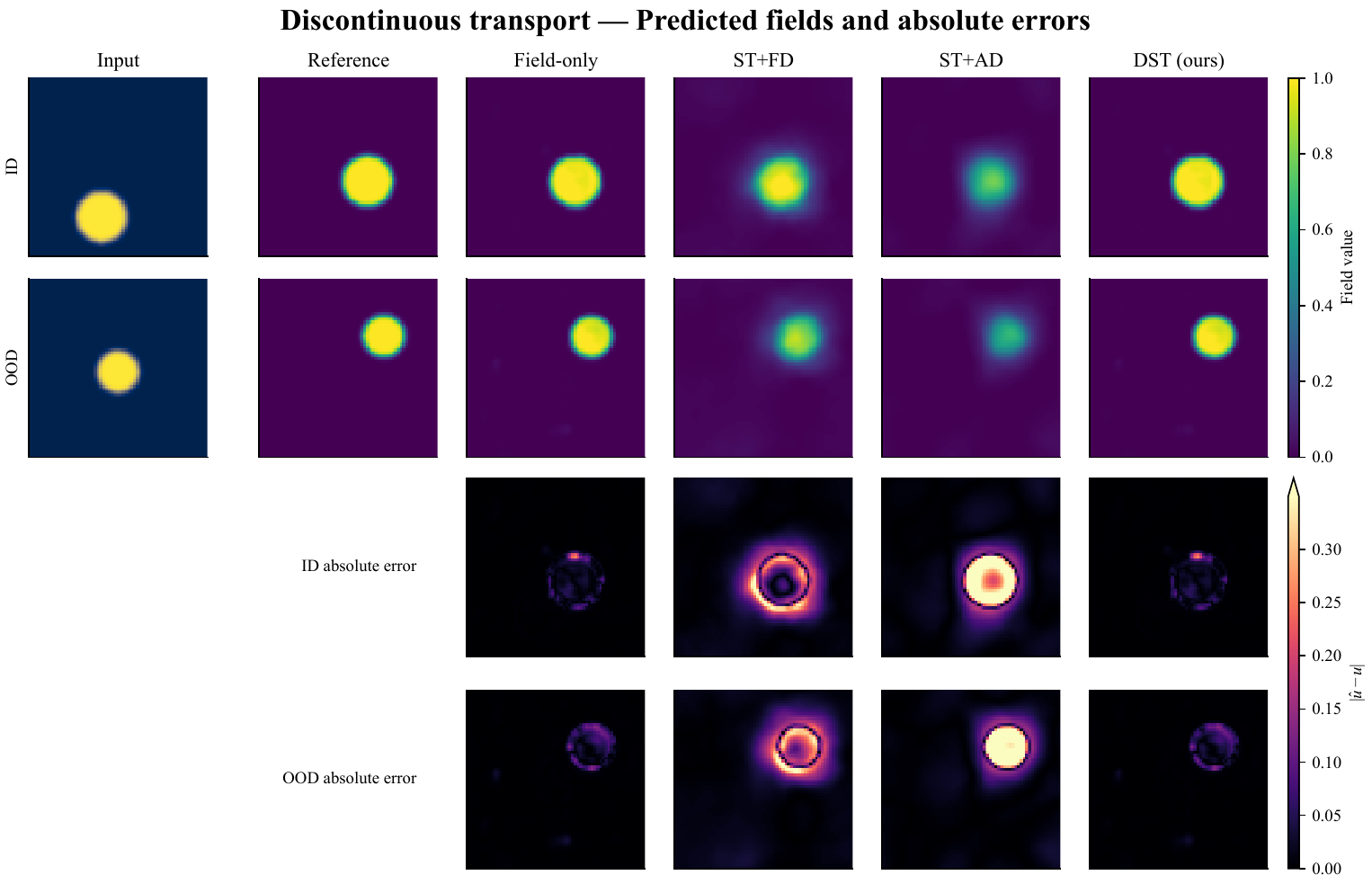}
  \caption{Discontinuous transport predictions on one ID and one OOD test instance. The first two rows show the input, reference, and predicted fields. The lower rows show the absolute error near the transported disk and in the surrounding field. Each color scale is shared across methods and splits.}
  \label{fig:rpb-discontinuous-fields}
  \par\medskip
  \includegraphics[width=0.94\linewidth]{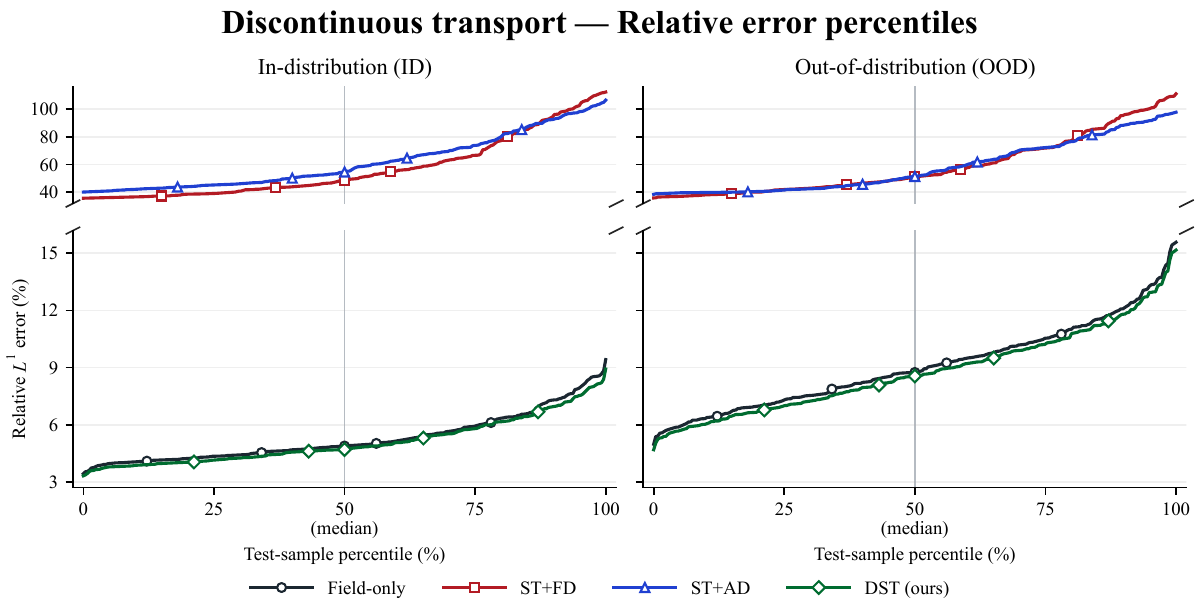}
  \caption{Relative $L^1$ error percentiles for the discontinuous transport ID and OOD test sets. Both panels use the same broken vertical scale, with the lower error range expanded. The markers at the 50th percentile indicate the medians.}
  \label{fig:rpb-discontinuous-errors}
\end{figure}

All four training methods use the same Fourier neural operator (FNO)~\citep{li2021fourier} for each task, with the configuration reported by \citet{raonic2023cno}.
Table~\ref{tab:rpb-settings} lists the data splits and FNO configurations. Appendix~\ref{app:training-settings} describes the training and validation protocol.

Field-Only uses field MSE. ST+FD uses the same centered finite-difference stencils on the reference and predicted grids to estimate their first- and second-order derivatives. ST+AD constructs a trigonometric interpolant of each field and differentiates both interpolants by automatic differentiation at the same coordinates. The two baselines use the same rule to select eligible centers.

DST uses tensor products of the compactly supported exponential bump factor in Section~\ref{sec:singular-field-prediction}. We integrate the predicted and reference fields against derivatives of the same tests to obtain first- and second-order distributional derivative actions. DOF and STDE speed up pointwise differentiation through forward derivative propagation and randomized Taylor-mode AD, respectively. We use ST+AD as the sole automatic differentiation baseline in this accuracy comparison.

We compute the relative $L^1$ error for each test instance and take its median separately over the in-distribution (ID) and out-of-distribution (OOD) test sets. For each seed, we average the medians over the eight tasks with equal weights. The overall error is the mean of the ID and OOD aggregates.

\begin{table}[!htbp]
  \centering
  \caption{Aggregate relative $L^1$ errors (\%) on RPB. Each entry is the mean $\pm$ sample standard deviation over three seeds.}
  \label{tab:rpb-results}
  \begin{tabular}{@{}lccc@{}}
    \toprule
    Method & ID & OOD & Overall \\
    \midrule
    Field-Only & $4.62\pm0.15$ & $5.93\pm0.34$ & $5.27\pm0.13$ \\
    ST+FD & $11.94\pm1.52$ & $12.83\pm1.42$ & $12.39\pm1.47$ \\
    ST+AD & $11.04\pm0.73$ & $12.04\pm0.62$ & $11.54\pm0.67$ \\
    DST (ours) & \bestresult{4.38\pm0.23} & \bestresult{5.48\pm0.30} & \bestresult{4.93\pm0.07} \\
    \bottomrule
  \end{tabular}
\end{table}

DST gives the lowest aggregate error on both test splits, with a larger gain over Field-Only on the OOD split (Table~\ref{tab:rpb-results}). In the Allen--Cahn OOD example, DST reduces the largest local errors (Figure~\ref{fig:rpb-allen-cahn-fields}). The reduction also extends into the upper tail of the OOD error distribution in the illustrated run (Figure~\ref{fig:rpb-allen-cahn-errors}).

ST+AD has a lower overall error than ST+FD. Both pointwise baselines have higher aggregate errors than Field-Only, chiefly because of discontinuous transport. Near the disk boundary, centered differences can magnify grid-scale variations, especially in second derivatives. Differentiating the trigonometric interpolant can amplify oscillations near the jump. The shared center-selection rule also rejects stencils that cross large jumps, limiting pointwise supervision at the front. DST integrates the field against derivatives of smooth, compactly supported test functions. When a support crosses the disk boundary, the action includes the jump contribution. Matching these actions can penalize displacement or smoothing of the front.

In the prediction maps, both pointwise baselines blur the disk boundary, and ST+AD substantially underestimates the field inside the disk (Figure~\ref{fig:rpb-discontinuous-fields}). DST retains a sharp front. Its test-set medians, averaged over three runs, are slightly lower than those of Field-Only on both splits. In the illustrated run, DST and Field-Only have much lower errors than the pointwise baselines throughout the displayed percentiles (Figure~\ref{fig:rpb-discontinuous-errors}).

\FloatBarrier
\subsection{Computational Scaling}
\label{sec:differentiation-cost}

Motivated by the high-dimensional and high-order differentiation problems studied by \citet{shi2024stde}, we benchmark the cost of computing the actions of the diagonal operator $\mathcal L_n=\sum_{i=1}^d\partial_{x_i}^n$. ST+FD, ST+AD, ST+DOF, ST+CTMAD, ST+STDE, and DST use the same conditional coordinate MLP for each configuration and seed. Each batch contains four 96-dimensional conditions and four tests. The tests are normalized tensor products with the compact polynomial factor $(1-t^2)_+^{12}$. The pointwise methods integrate the operator evaluated at the quadrature nodes against the test function. DST integrates the field values against the corresponding derivatives of the test function, as in Eq.~(\ref{eq:derivative-action}).

We measure evaluation latency and arithmetic FLOPs per batch, training speed (steps/s), and peak allocated GPU memory during Adam updates. Evaluation latency is the median of three synchronized timings after one warm-up. For training, all methods use field and action targets from the same manufactured sine field. The elapsed time covers four Adam updates, validation after the first and last updates, and writing the best checkpoint. Test nodes and weights are prepared before timing. All computations in the benchmark use double precision.

\begin{figure}[!htbp]
  \centering
  \includegraphics[width=\linewidth]{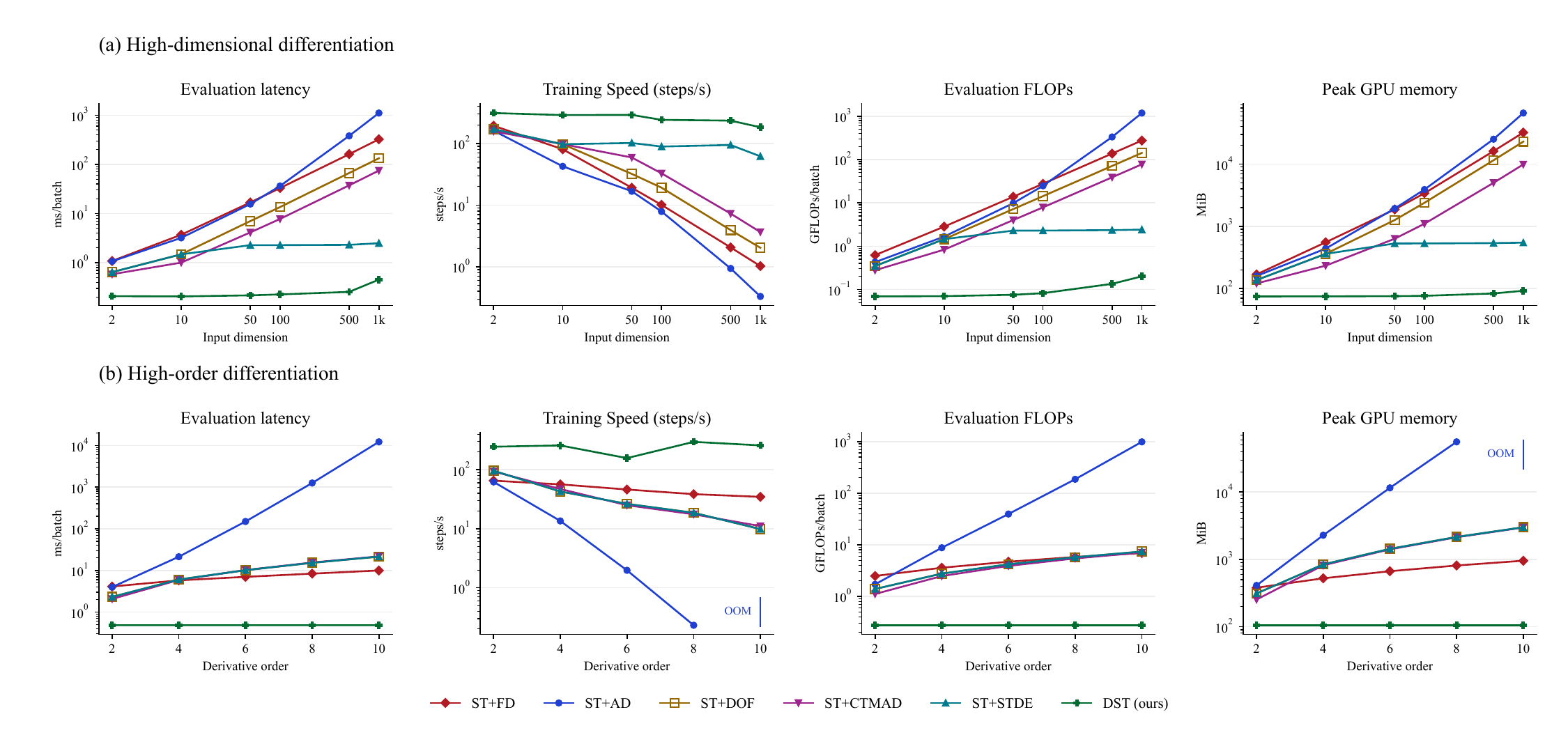}
  \caption{Computational scaling with (a) input dimension at fixed derivative order $n=2$ and (b) derivative order at fixed input dimension $d=2$. Evaluation latency and arithmetic FLOPs are measured per batch. Training speed covers the timed run, and peak GPU memory is measured during the Adam updates. Points give means over ten seeds. OOM indicates that the available GPU memory was exceeded. ST denotes Sobolev Training, and DST denotes Distributional Sobolev Training.}
  \label{fig:differentiation-cost}
\end{figure}

In the dimension sweep, we fix $n=2$ and vary $d\in\{2,10,50,100,500,1000\}$ with 256 scrambled Sobol nodes per test. Our ST+DOF baseline uses full-direction Taylor propagation at each tested order. ST+STDE samples up to 16 coordinate directions and rescales their sum. ST+CTMAD retains lower-order coefficients by direction and propagates the sum of the highest-order coefficients within each direction block. When ST+STDE uses all coordinate directions, it shares the ST+DOF measurements.

Figure~\ref{fig:differentiation-cost}(a) shows that the cost of full-direction pointwise differentiation rises with input dimension. Direction sampling moderates that growth for ST+STDE. DST has the lowest mean latency, arithmetic cost, and peak memory, and the highest mean training speed at every tested dimension. Its precomputed weights absorb the sum over directions, keeping the number of field evaluations and weighted reductions fixed. Wider coordinate inputs add work to the forward pass.

In the order sweep, we fix $d=2$ and vary $n\in\{2,4,6,8,10\}$ using the same $32\times32$ Gauss--Legendre nodes per test at each order. DST retains the best mean on all four metrics across this sweep (Figure~\ref{fig:differentiation-cost}(b)). Its evaluation FLOPs and peak memory remain unchanged across orders, and its latency and training speed vary little. Increasing the order changes the precomputed weights but leaves the field evaluation and reduction intact. Repeated reverse-mode differentiation has the steepest growth in cost. At tenth order, ST+AD completes evaluation and runs out of memory during training for every seed. 

\subsection{Ablation and Parameter Sensitivity}
\label{sec:ablation-study}

We revisit the manufactured problems in Section~\ref{sec:singular-field-prediction} to ask how field and distributional derivative supervision contribute to prediction near singularities. We then vary the derivative loss weight and the test-function settings to see how these choices affect prediction accuracy and training cost.

\begin{table}[!htbp]
  \centering
  \caption{Field RMSE for the five supervision settings. Errors are in units of $10^{-3}$ and are reported as mean $\pm$ sample standard deviation over ten seeds.}
  \label{tab:ablation-supervision}
  \small
  \begin{tabular*}{\linewidth}{@{\extracolsep{\fill}}lcccc@{}}
    \toprule
    & \multicolumn{2}{c}{Curved jump interface} & \multicolumn{2}{c}{Line heat source} \\
    \cmidrule(lr){2-3}\cmidrule(l){4-5}
    Supervision & Full domain & Singular region & Full domain & Singular region \\
    \midrule
    Field-Only & $115.30\pm4.47$ & $334.69\pm4.96$ & $15.27\pm1.18$ & $25.92\pm2.54$ \\
    Distributional derivative only & $328.45\pm124.92$ & $450.28\pm106.47$ & $194.72\pm102.22$ & $195.29\pm103.26$ \\
    DST (first order) & $104.37\pm3.56$ & $310.03\pm7.98$ & $12.78\pm2.28$ & $13.60\pm2.47$ \\
    DST (second order) & $109.20\pm6.74$ & $301.67\pm10.21$ & $10.82\pm1.47$ & $10.56\pm1.44$ \\
    DST & \bestresult{102.57\pm5.38} & \bestresult{301.12\pm6.48} & \bestresult{10.06\pm1.57} & \bestresult{10.13\pm2.06} \\
    \bottomrule
  \end{tabular*}
\end{table}

Adding either derivative order to the field loss lowers the mean RMSE both over the full domain and near the singularity. Joint first- and second-order supervision gives the lowest mean errors among the settings in Table~\ref{tab:ablation-supervision}. Training on derivative actions alone gives the highest errors in both problems. A spatially constant shift leaves the derivative actions unchanged, so the field loss helps fix the overall level of the prediction. Among the single-order DST variants, first-order supervision gives a lower full-domain error in the curved-interface problem, and second-order supervision gives a lower error near the interface. For the line source, second-order supervision gives lower mean errors in both regions. This is consistent with the slope jump contributing a singular term to the second derivative of the temperature field.

The weight sweep examines how strongly the derivative actions should influence the fit (Figure~\ref{fig:sensitivity-weight}). In the curved-interface problem, increasing the derivative weight initially lowers both mean errors. At the upper end of the sweep, the error near the jump levels off and the full-domain error rises again. In the line-source problem, both errors reach their minima at smaller weights and rise as the derivative weight increases further. The balance between field and derivative supervision therefore depends on the problem.

\begin{figure}[!htbp]
  \centering
  \includegraphics[width=0.96\linewidth]{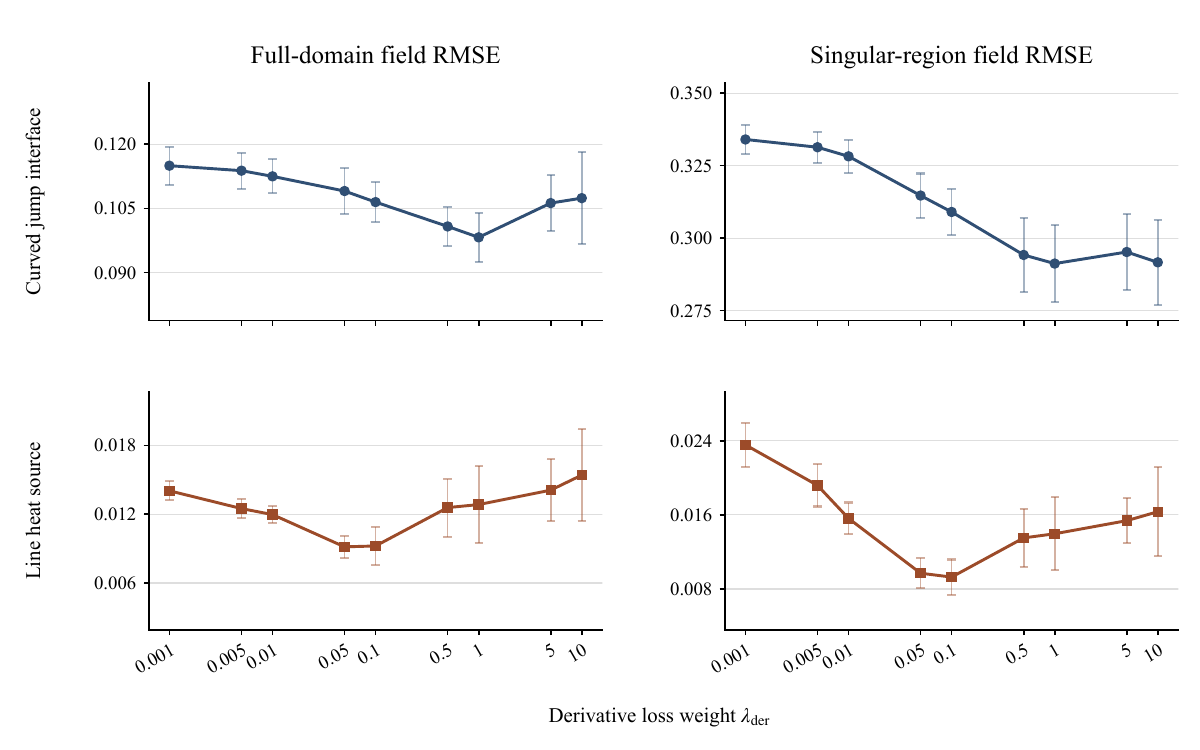}
  \caption{Sensitivity of full-domain and singular-region field RMSE to the derivative loss weight. The horizontal axis is logarithmic. Points and error bars show the mean and sample standard deviation over ten seeds.}
  \label{fig:sensitivity-weight}
\end{figure}

The support sweep probes the spatial scale at which the derivative actions supervise the field (Figure~\ref{fig:sensitivity-support}). In the curved-interface problem, the errors vary little across the tested support sizes, with a shallow minimum at an intermediate range. The line-source errors fluctuate more across neighboring settings and reach their lowest means at the same range.

\begin{figure}[!htbp]
  \centering
  \includegraphics[width=0.96\linewidth]{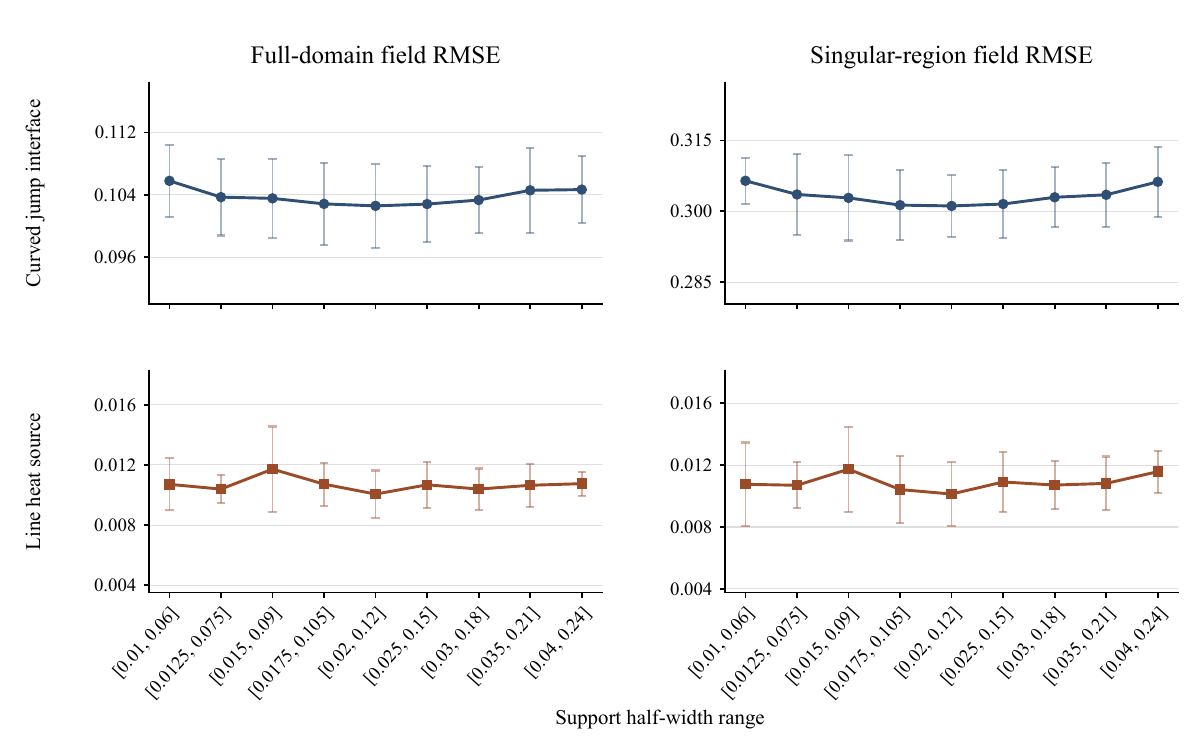}
  \caption{Sensitivity of full-domain and singular-region field RMSE to the range of test-function support half-widths. Points and error bars show the mean and sample standard deviation over ten seeds.}
  \label{fig:sensitivity-support}
\end{figure}

The test-count sweep examines how much accuracy improves when each update uses more derivative actions (Figure~\ref{fig:sensitivity-count}). Increasing the count from the low end of the sweep reduces both mean errors in each problem. At higher counts, the curved-interface gains taper off and the line-source errors fluctuate. Peak GPU memory continues to rise, and training speed varies without a clear trend. A moderate test count thus captures most of the observed accuracy gain at a lower memory cost than the largest counts.

\begin{figure}[!htbp]
  \centering
  \includegraphics[width=\linewidth]{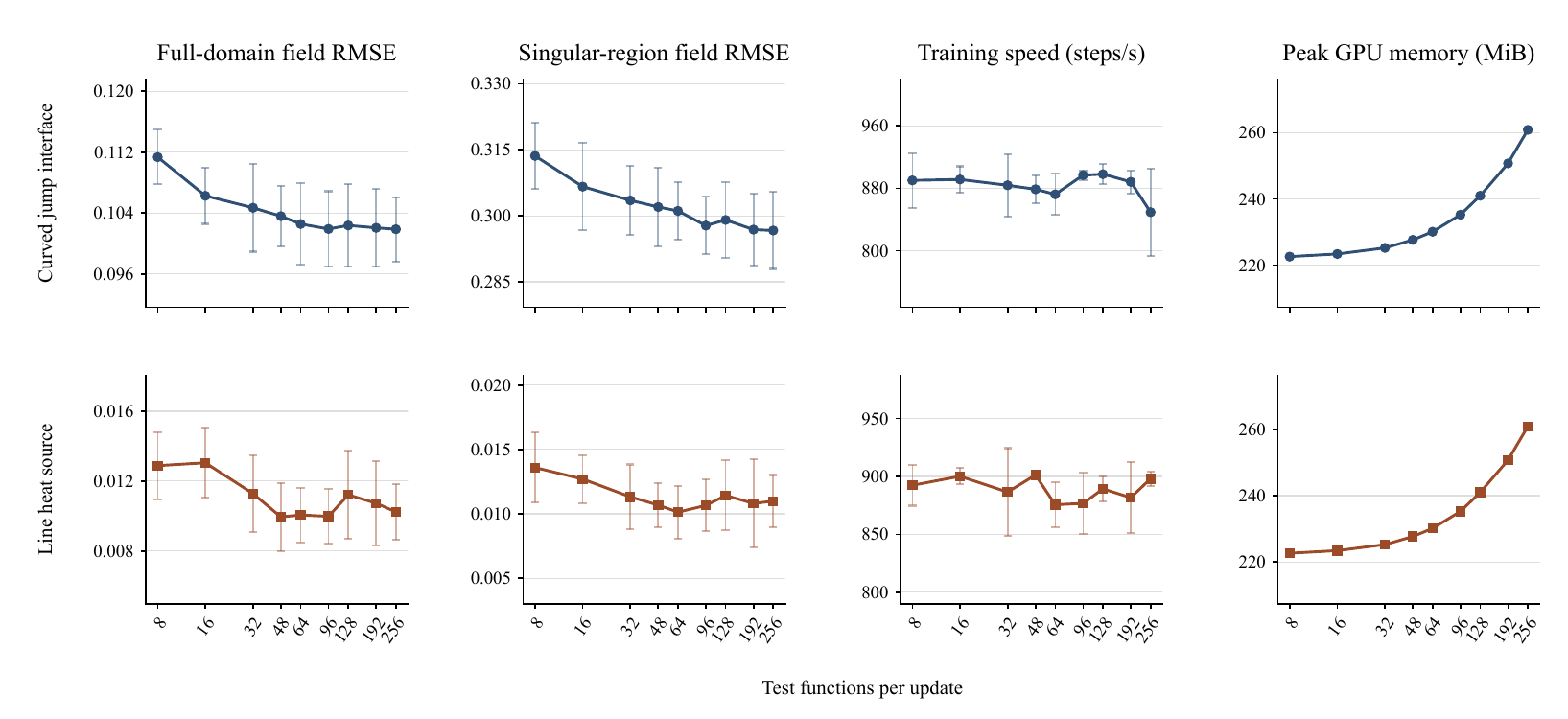}
  \caption{Effect of the number of test functions per update on full-domain and singular-region field RMSE, end-to-end training speed, and peak allocated GPU memory during training updates. Points and error bars show the mean and sample standard deviation over ten seeds.}
  \label{fig:sensitivity-count}
\end{figure}

\FloatBarrier
\endgroup
\section{Conclusion}
\label{sec:conclusion}

Distributional Sobolev Training augments field-value supervision by matching the distributional derivative actions of the predicted and reference fields on the same compactly supported test functions.
Moving differentiation onto the test functions lets the same integral formulation account for jumps in the field or its gradient and accommodate higher derivative orders.
In the manufactured problems, DST reduced field errors near both types of jumps, and the ablation favored combining field supervision with first- and second-order actions.
DST also achieved the lowest aggregate error among the methods compared on both splits of the Representative PDE Benchmarks.
In the scaling benchmarks, precomputed weights let DST reuse field evaluations and reduce the cost of derivative supervision across the tested dimensions and orders.

Future work could adapt the test-function supports to local field structure and control quadrature error in more complex geometries and higher-dimensional domains.
This would help determine which features can be resolved at a given integration budget.
The formulation also provides a basis for studying mixed higher-order derivatives and more general PDE operators.
Graph neural networks offer a way to investigate these extensions on unstructured meshes, where the quadrature must account for the mesh geometry.

\bibliographystyle{unsrtnat}
\begingroup
  \renewcommand{\bibfont}{\small}
  \setlength{\bibsep}{1pt plus 1pt}
  \bibliography{references}
\endgroup

\appendix
\counterwithin{table}{section}
\section{Experimental Settings}
\label{app:experimental-settings}

We specify the manufactured solutions and benchmark datasets, then list the network and training configurations.

\subsection{Manufactured PDE Datasets}
\label{app:manufactured-data}

Each dataset contains 100 instances sampled on an $80\times80$ cell-centered grid. We use seed 42 for data generation and split the instances into 70 for training, 20 for validation, and 10 for testing. The ablation and sensitivity experiments reuse the curved-interface and line-source datasets.

\medskip
\noindent\textit{L-shaped Poisson problem.}
On the L-shaped domain $\Omega=(-1,1)^2\cap\{(x,y):x<0\ \mbox{or}\ y>0\}$, we set $f=-\Delta u$ and impose $u=0$ on $\partial\Omega$. We prescribe
\[
  u=r^{2/3}\sin(2\vartheta/3)(1-x^2)(1-y^2)
  \bigl[1+0.08\,\mathbf a^{\mathsf T}\mathbf b(x,y)\bigr],
  \qquad
  \mathbf b=(x^2,y^2,xy,x^2y,xy^2,x^2y^2)^{\mathsf T},
\]
where $(r,\vartheta)$ are polar coordinates about the reentrant corner, with $\vartheta$ measured from the positive $x$ axis. The six entries of $\mathbf a$ are sampled independently from $U[-1,1]$ and form the network input. We use the grid on the enclosing square and set the reference field to zero outside the L-shaped domain.

\medskip
\noindent\textit{Curved jump interface.}
In Eq.~(\ref{eq:experiment-advection-diffusion}), we set $\kappa=0.2$ and $v=0.5$. Using the inflow profile $g$ defined in Section~\ref{sec:singular-field-prediction}, we prescribe
\[
  \widetilde u(x,\eta)=x(1-x)p(\eta)+w(x)g(\eta), \quad
  p(\eta)=c_0+c_1\sin(2\pi\eta)+c_2\cos(2\pi\eta), \quad
  w(x)=\frac{1-\exp[(v/\kappa)(x-1)]}{1-\exp(-v/\kappa)}.
\]
The source in streamline coordinates is $\widetilde f=[2\kappa+v(1-2x)]p(\eta)$. The independent draws are $b\sim U[-0.15,0.15]$, $A\sim U[0.6,1.4]$, $\xi\sim U[0.25,0.75]$, and $c_i\sim U[-1,1]$ for $i=0,1,2$. The network receives the source sampled at an $8\times8$ grid of cell centers and 32 equal-width inflow interval averages.

\medskip
\noindent\textit{Line heat source.}
In Eq.~(\ref{eq:experiment-line-source}), we set $\kappa=\beta=1$ and prescribe
\[
  q_\ell(x)=A\bigl[\sin(\pi x)+(s/2)\sin(2\pi x)\bigr], \qquad
  u(x,y)=\frac{q_\ell(x)}{\kappa}\min(y,y_h)\bigl[1-\max(y,y_h)\bigr]
        +B\sin(\pi x)\sin(\pi y).
\]
We obtain $q_{\mathrm{area}}$ by substituting $u$ into the equation on either side of $y_h$. The independent draws are $A\sim U[0.6,1.4]$, $s\sim U[-0.2,0.2]$, $y_h\sim U[0.25,0.75]$, and $B\sim U[0.02,0.15]$. The network receives $q_{\mathrm{area}}$ sampled at an $8\times8$ grid of cell centers and both $q_\ell$ and $y_hq_\ell$ sampled at the centers of 16 equal intervals along the heater.

\subsection{Representative PDE Benchmarks}
\label{app:rpb-settings}

Table~\ref{tab:rpb-settings} lists the grid, split sizes, and FNO architecture for each task. The wave, transport, Allen--Cahn, and Navier--Stokes tasks map initial fields to the published target snapshots at $T=5$, $1$, $0.0002$, and $1$, respectively. Poisson maps forcing to the solution, Darcy maps the permeability field to the solution, and the airfoil task maps geometry to steady density~\citep{raonic2023cno}. Following the original benchmark preprocessing, we use Fourier downsampling to bring the supplied $128\times128$ Navier--Stokes OOD inputs and targets to the $64\times64$ training resolution.

\begin{table}[!htbp]
  \centering
  \caption{RPB dataset sizes and task-specific FNO architectures reported by \citet{raonic2023cno}.}
  \label{tab:rpb-settings}
  \small
  \renewcommand{\arraystretch}{1.12}
  \setlength{\tabcolsep}{3pt}
  \begin{tabular*}{\linewidth}{@{\extracolsep{\fill}}lcrrrrrrrr@{}}
    \toprule
    & & \multicolumn{4}{c}{Instances} & \multicolumn{4}{c}{FNO} \\
    \cmidrule(lr){3-6}\cmidrule(l){7-10}
    Task & Grid & Train & Val. & ID & OOD & Layers & Width & Modes & Padding \\
    \midrule
    Poisson                 & $64\times64$   & 1,024 & 128 & 256 & 256 & 5 &  16 & 16 & 0 \\
    Wave                    & $64\times64$   &   512 & 128 & 256 & 256 & 4 &  16 & 20 & 0 \\
    Smooth transport        & $64\times64$   &   512 & 256 & 256 & 256 & 5 &  32 & 20 & 4 \\
    Discontinuous transport & $64\times64$   &   512 & 256 & 256 & 256 & 5 &  32 & 16 & 4 \\
    Allen--Cahn             & $64\times64$   &   256 & 128 & 128 & 128 & 3 &  16 & 20 & 0 \\
    Navier--Stokes          & $64\times64$   &   750 & 128 & 128 & 128 & 5 & 128 & 16 & 0 \\
    Darcy flow              & $64\times64$   &   256 & 128 & 128 & 128 & 2 &  16 & 24 & 0 \\
    Airfoil                 & $128\times128$ &   750 & 128 & 128 & 128 & 3 &  32 & 24 & 8 \\
    \bottomrule
  \end{tabular*}
\end{table}

\subsection{Model and Training Settings}
\label{app:training-settings}

Table~\ref{tab:training-settings} lists the common settings. The MLP dimensions denote the number and width of the $\tanh$ hidden layers.

For the L-shaped plate and the two manufactured comparisons, the derivative-loss methods share the candidate weights $\{0.001,0.01,0.1,1,10\}$. Each run retains the checkpoint with the lowest validation field MSE. For each case and method, we choose the weight with the lowest mean of these scores across seeds. The selected DST weights are $10$ for the L-shaped plate, $1$ for the curved interface, and $0.1$ for the line source. The corresponding pointwise weights are $0.01$ for the L-shaped plate ($0.1$ for ST+STDE) and $0.001$ for both manufactured comparisons.

In the ablation and sensitivity experiments, we select checkpoints by evaluating each run's training loss on the validation set. For DST, this loss sums field MSE and the weighted distributional derivative loss. We use a derivative weight of $0.25$ for the DST variants in the supervision ablation and for the support-width and test-count sweeps. Field-only uses validation field MSE in both the main and ablation experiments.

For RPB, we take the task-specific FNO parameters and the training-budget value of 1,000 from \citet{raonic2023cno}. Our scripts use Adam with weight decay $10^{-6}$ and sample up to 256 grid points per field for the field loss by default. ST+FD, ST+AD, and DST use the same candidate weights given above. By default, checkpoints minimize the median relative $L^1$ error over eight evenly spaced validation fields. For each task and method, we choose the weight with the lowest mean of those scores across seeds.

\begin{table}[!htbp]
  \centering
  \caption{Network and training settings. Adam update counts are per run. Arrows indicate the initial and terminal learning rates.}
  \label{tab:training-settings}
  \small
  \renewcommand{\arraystretch}{1.16}
  \setlength{\tabcolsep}{4pt}
  \begin{tabular*}{\linewidth}{@{\extracolsep{\fill}}llcrl@{}}
    \toprule
    & & \multicolumn{3}{c}{Training} \\
    \cmidrule(l){3-5}
    Experiment & Network & Seeds & Adam updates & Learning rate \\
    \midrule
    L-shaped Poisson          & MLP ($3\times60$)  & 1--10      & 2,000 & $2\times10^{-3}\to6\times10^{-5}$ \\
    Manufactured cases        & MLP ($3\times100$) & 1--10      & 5,000 & $10^{-3}\to3\times10^{-5}$ \\
    RPB                       & FNO               & 11, 22, 33 & 1,000 & $10^{-3}$ \\
    Computational scaling     & MLP ($3\times64$)  & 1--10      &     4 & $10^{-3}$ \\
    Ablation and sensitivity  & MLP ($3\times100$) & 1--10      & 5,000 & $10^{-3}\to3\times10^{-5}$ \\
    \bottomrule
  \end{tabular*}
\end{table}

\end{document}